\documentclass[letterpaper]{article} 
\usepackage{aaai2027}  
\usepackage[hyphens]{url}  
\usepackage{graphicx} 
\usepackage{natbib}  
\usepackage{caption} 
\usepackage{algorithm}
\usepackage{algorithmic}

\usepackage{newfloat}
\usepackage{listings}
\DeclareCaptionStyle{ruled}{labelfont=normalfont,labelsep=colon,strut=off} 
\floatstyle{ruled}
\newfloat{listing}{tb}{lst}{}
\floatname{listing}{Listing}

\usepackage{booktabs}
\usepackage{booktabs}
\usepackage{amsmath,amssymb}   %
\title{ELDA: Repair-Free Autoregressive Generation of Gate-Level Circuit Graphs via\\Endpoint-Level Demand Assignment}
\author{
    Yue Yuan,
    Jiajia Zhang,
    Zewei Zhou,
    Shan Shen\corresponding,
    Daying Sun\corresponding
}
\affiliations{
    Nanjing University of Science and Technology\\

    Nanjing, China\\
    \{yuanyue1801, shanshen, hasdysun\}@njust.edu.cn
}

\begin{document}

\maketitle

\begin{abstract}
AI-assisted circuit design increasingly relies on large-scale, verifiable gate-level data. Register-transfer-level (RTL) generation methods produce behavioral descriptions that must undergo logic synthesis and technology mapping to obtain gate-level netlists instantiated from a target standard-cell library. By contrast, existing graph generators model only cell types and cell-level adjacency, leaving load-pin identities, driver endpoints, and complete source-to-demand assignments underdetermined; consequently, even topologically valid graphs require semantic completion or connectivity repair before structural Verilog export. We propose Endpoint-Level Demand Assignment (ELDA), a repair-free framework for generating endpoint-complete gate-level circuits. ELDA represents endpoint structures and complete assignments as a deterministic sequence modeled by an autoregressive language model. Circuit-state-constrained decoding enforces endpoint legality, complete demand coverage, consistency between declared assignment budgets and realized assignments, and combinational-topology safety, enabling direct structural Verilog export without repair. We further construct an auditable benchmark of 191,726 source-clean gate-level circuit samples. Across 1,024 one-shot attempts without resampling, backtracking, retries, or filtering, ELDA achieves 100\% object completeness, ELDA validity, repair-free Verilog export, and Yosys read/check success, while preserving structural fidelity and cutting held-out physical-design prediction error by 20--40\% and improving diffusion-based placement.
\end{abstract}

\begin{links}
    \link{Code}{https://github.com/ShenShan123/ELDA}
\end{links}

\begin{figure}[t]
  \centering
  \includegraphics[width=\columnwidth,
    trim=13mm 5mm 10mm 5mm,
    clip]{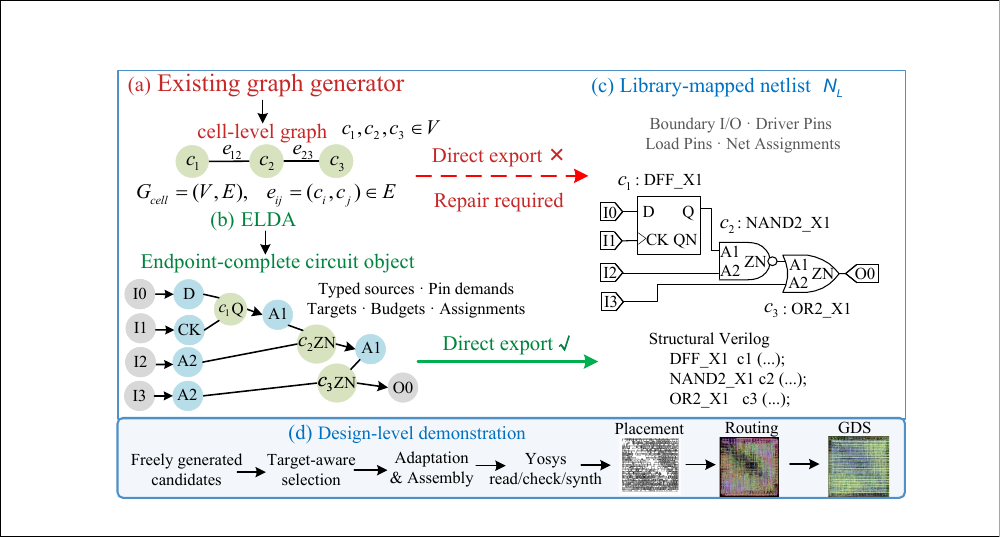}
  \caption{Task motivation and evaluation scope. (a) Existing generators produce cell-level graphs requiring endpoint repair. (b) ELDA generates endpoint-complete objects for direct, repair-free export to (c) library-mapped gate-level netlists. (d) Selected candidates are adapted and assembled for synthesis-to-routed-GDS validation.}
  \label{fig:motivation}
\end{figure}

\section{Introduction}
Artificial intelligence for electronic design automation (AI-for-EDA) increasingly depends on large-scale, high-quality circuit data. OpenABC-D, CircuitNet, and R2G \cite{chowdhury2021openabcd,chai2023circuitnet,zhou2026r2g} have expanded resources for learning-based circuit design, but mainly support prediction and representation learning. In physical design---timing, wirelength, power, switching-activity prediction, and generative placement \cite{xie2018routenet,zhang2020grannite,guo2022timinggcn,lee2025chipdiffusion}---learning models operate directly on gate-level netlist structure rather than register-transfer-level (RTL) behavior, yet realistic library-mapped netlists remain scarce.

Existing methods operate at different abstraction levels. 
RTL generators such as VeriGen and SynCircuit \cite{thakur2024verigen,liu2025syncircuit} leave standard-cell selection and pin-level connectivity to synthesis and technology mapping.
General-purpose graph generators such as GraphRNN and DiGress \cite{you2018graphrnn,vignac2023digress} model cell-level graphs but omit load-pin identities, driver endpoints, and complete source-to-demand assignments, requiring repair before Verilog export (Fig.~\ref{fig:motivation}(a)). Circuit-specific methods generate logic networks from truth tables, DAGs, or AIGs \cite{wu2025architect,zhou2025hcd}, but do not determine complete pin-level connectivity under a target standard-cell library. Technical appendices (Appendices A--E, including extended related work) are provided in our code repository.

We propose Endpoint-Level Demand Assignment (ELDA), to our knowledge the first learned generator of pin-complete, library-mapped gate-level netlists that export directly without repair. ELDA uses a Source--Demand representation of typed cells, pin-slot demands, typed sources with assignment budgets, and complete assignments (Fig.~\ref{fig:motivation}(b)). Circuit-state-constrained decoding enforces reference consistency, exact demand coverage, target--budget--assignment consistency, valid termination, and combinational-topology safety, supporting direct structural Verilog export without repair (Fig.~\ref{fig:motivation}(c)) and assembly for synthesis-to-routed-GDS validation (Fig.~\ref{fig:motivation}(d)).

The main contributions are:
\begin{enumerate}
\item \textbf{Endpoint-complete graph modeling and sequence representation.} ELDA models gate-level circuits as endpoint-complete objects serialized into deterministic token sequences, preserving cells, pin demands, driver endpoints, and complete assignments for repair-free structural Verilog export.
\item \textbf{Circuit-state-constrained autoregressive decoding.} ELDA incrementally maintains partial-circuit state during decoding, enforcing reference validity, exact demand coverage, remaining-assignment feasibility, budget consistency, and combinational-topology safety.
\item \textbf{Liberty-aware graph realization, repair audit, and physical-design validation.} A deterministic algorithm realizes and audits graph generators lacking endpoint semantics; in contrast, ELDA exports natively without repair and improves downstream physical-design prediction and generative placement.
\end{enumerate}

\section{Problem Formulation}

\begin{figure}[t]
  \centering
  \includegraphics[width=\columnwidth,
    trim=13mm 7.5mm 10mm 5mm,
    clip]{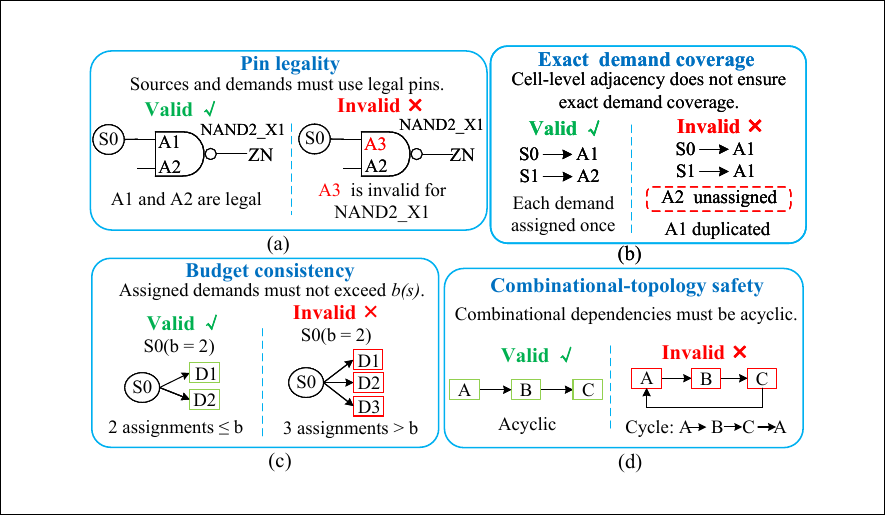}
  \caption{Four circuit-specific constraints enforced by ELDA: (a) pin legality, (b) exact demand coverage, (c) source-budget consistency, and (d) combinational-topology safety.}
\label{fig:constraints}
  \label{fig:constraints}
\end{figure}

\subsection{From RTL to Circuit Layouts}
An RTL description captures circuit behavior through combinational operations and sequential state updates. Given a target standard-cell library $\mathcal{L}$, logic synthesis and technology mapping transform RTL into a technology-mapped gate-level netlist:
\begin{equation}
\mathrm{RTL} \xrightarrow[\mathcal{L}]{\text{logic synthesis and technology mapping}} \mathcal{N}_{\mathcal{L}}.
\label{eq:rtl2nl}
\end{equation}
The library $\mathcal{L}$ specifies the function, input and output pins, and combinational or sequential attributes of each standard-cell type. The mapped netlist $\mathcal{N}_{\mathcal{L}}$, typically emitted as gate-level Verilog, contains standard-cell instances and nets, each connecting a cell-output, boundary-input, or constant source to one or more cell-input or boundary-output loads. $\mathcal{N}_{\mathcal{L}}$ can be projected into a cell-level graph $G_{\mathrm{cell}} = (V, E)$, where standard-cell instances are typed nodes, boundary inputs and constants are special source nodes, and an edge $c_i \to c_j$ is added whenever an output of $c_i$ drives an input of $c_j$ (a multi-load net induces one edge per load cell).

\subsection{Circuit-Specific Structure and Semantics}
A cell-level edge $c_i \to c_j$ indicates a signal dependency but does not identify the participating driver and load pins, which matters for cells with multiple outputs or asymmetric inputs. Complete gate-level connectivity instead requires typed sources---cell-output pins, boundary inputs, and constants---and an assignment for every cell-input-pin demand. Demands sharing a source form a net and determine its realized usage.

Figure~\ref{fig:constraints} summarizes the legality conditions: all referenced instances, pins, sources, and demands must be declared and library-valid; every demand must be assigned exactly once; each source must realize its declared usage target without exceeding its structural assignment budget; and the combinational dependency graph must be acyclic, while feedback across sequential boundaries is allowed. Together with the record-ordering and interface-semantic requirements of the Source--Demand representation, these conditions define \emph{ELDA validity}. Because a cell-level graph is a lossy projection omitting driver endpoints, load-pin identities, net grouping, and complete source-to-demand assignments, gate-level generation must model endpoint structures and complete assignments jointly.

\subsection{Repair-Free Endpoint-Complete Generation}
Exporting an incomplete cell-level graph as structural Verilog requires post-generation \emph{repair}: \emph{semantic completion} (inferring missing types, pins, or assignments) and \emph{structural modification} (adding, removing, or reassigning connections). ELDA instead generates endpoint-complete objects specifying typed cells, sources, input-pin demands, usage targets, assignment budgets, and complete assignments; the exporter emits instances, nets, and connections directly without supplying missing semantics or modifying assignments (\emph{repair-free generation}).

\section{ELDA Framework}

\begin{figure*}[t]
  \centering
  \includegraphics[width=0.98\textwidth,
        trim={27.5bp 18.5bp 30.5bp 29.9bp},
        clip]{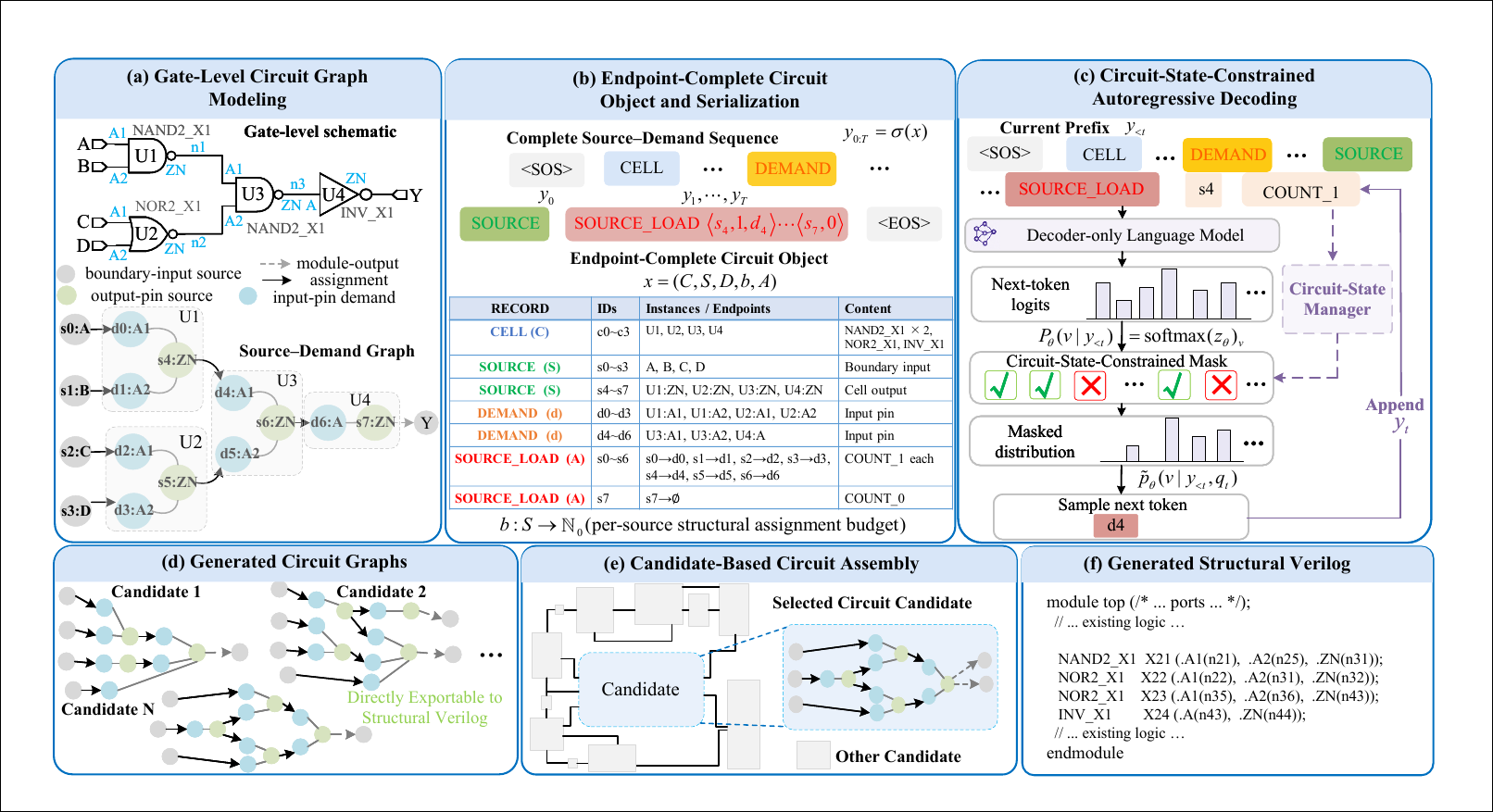}
  \caption{Overview of ELDA. (a) Gate-level circuit graph modeling. (b) Endpoint-complete object serialization. (c) Circuit-state-constrained autoregressive decoding. (d) Generated circuit candidates. (e) Candidate-based design-level assembly. (f) Deterministic export to structural Verilog.}
\label{fig:overview}
  \label{fig:overview}
\end{figure*}

\subsection{Framework Overview}
ELDA combines endpoint-complete serialization, autoregressive modeling, and circuit-state-constrained decoding in four steps (Fig.~\ref{fig:overview}).
\textbf{(1)~Represent} (Fig.~\ref{fig:overview}(a)--(b)): serialize a technology-mapped circuit into deterministic \texttt{CELL}, \texttt{DEMAND}, \texttt{SOURCE}, and \texttt{SOURCE\_LOAD} records encoding cells, pin demands, typed sources with assignment budgets, and complete assignments.
\textbf{(2)~Propose} (Fig.~\ref{fig:overview}(c)): starting solely from the start-of-sequence (\texttt{SOS}) token, a decoder-only language model jointly generates circuit size, cells, endpoints, budgets, and assignments via next-token prediction.
\textbf{(3)~Check and mask} (Fig.~\ref{fig:overview}(c)): the Circuit-State Manager maps the prefix to a partial state and masks continuations violating record structure, endpoint legality, assignment feasibility, budget consistency, or acyclicity, enabling the end-of-sequence (\texttt{EOS}) token only upon complete valid closure.
\textbf{(4)~Export and assemble} (Fig.~\ref{fig:overview}(d)--(f)): accepted candidates export directly to structural Verilog without repair, or assemble into target scaffolds via boundary endpoints while preserving all internal instances, pins, and assignments (Appendices D.1, D.2, and E.4).

\subsection{Endpoint-Complete Source--Demand Serialization and Autoregressive Modeling}
ELDA represents a gate-level circuit as an endpoint-complete Source--Demand object
\begin{equation}
x = (C, S, D, b, \mathcal{A}),
\label{eq:sd_object}
\end{equation}
where $C$ is the set of standard-cell instances; $S$ contains cell-output, boundary-input, and constant sources; $D$ contains Liberty input-pin demands; $b(s)$ is a generated structural assignment bound (counting internal demands rather than a Liberty-derived electrical fanout limit); and $\mathcal{A}: D \to S$ is the complete internal source-assignment map.

Figure~\ref{fig:overview}(a)--(b) illustrates the four record types. \texttt{CELL} declares a cell identifier and type; \texttt{DEMAND} declares a load-cell input pin; and \texttt{SOURCE} declares a typed source endpoint and its assignment budget. A source-load record
\begin{equation}
\langle \texttt{SOURCE\_LOAD}, s, n, d_1, \dots, d_n \rangle
\label{eq:source_load}
\end{equation}
(abbreviated $\langle s, n, d_1, \dots, d_n \rangle$ in Fig.~\ref{fig:overview}(b), e.g., $\langle s_4, 1, d_4 \rangle$ for \texttt{U1:ZN} driving \texttt{U3:A1} and $\langle s_7, 0 \rangle$ for unloaded \texttt{U4:ZN}) assigns demands $d_1, \dots, d_n$ to source $s$, with exact usage $u(s) = n = |\mathcal{A}^{-1}(s)| \le b(s)$. Because $u(s)$ is determined by $\mathcal{A}$, it is not a separate component of $x$. Every demand occurs in exactly one \texttt{SOURCE\_LOAD} record, uniquely determining its driver and net membership. For clarity, Fig.~\ref{fig:overview} omits the \texttt{SOURCE\_KIND} and \texttt{SOURCE\_ROLE} fields specifying source type and endpoint role.

A complete sequence follows
\begin{equation}
\begin{aligned}
\texttt{SOS} &\to \texttt{CELL} \to \texttt{DEMAND} \\
             &\to \texttt{SOURCE} \to \texttt{SOURCE\_LOAD} \to \texttt{EOS}.
\end{aligned}
\label{eq:seq_order}
\end{equation}
Records and local identifiers are deterministically ordered within each section, yielding a unique dependency-ordered serialization $y = \sigma(x) = (y_0, \dots, y_T)$ with $y_0 = \texttt{SOS}$. ELDA models
\begin{equation}
p_\theta(y_{1:T} \mid y_0) = \prod_{t=1}^{T} p_\theta(y_t \mid y_{<t}),
\label{eq:ar_factor}
\end{equation}
and is trained by teacher-forced next-token prediction. The dependency order lets each prefix constrain later decisions: cell types determine valid Liberty pins, while source endpoints and budgets constrain assignments.

\paragraph{Module-Output Bindings.}
External module outputs bind to existing sources via $b_{\mathrm{out}}: P_{\mathrm{out}} \to S$ rather than forming cell-input demands in $D$; \texttt{OUTPUT\_PIN} denotes a standard-cell output pin rather than a module-output annotation. Because $b_{\mathrm{out}}$ need not be injective, one source can serve both roles: in Fig.~\ref{fig:overview}(a), $s_4$ (\texttt{U1:ZN}) drives $d_4$ (\texttt{U3:A1}), so $\mathcal{A}(d_4) = s_4$ consumes budget, and an output port $p$ may also observe it via $b_{\mathrm{out}}(p) = s_4$, emitted as an \texttt{assign} statement with no added cell or internal budget cost. Standalone evaluations bind unloaded cell-output sources to ports by default (e.g., $b_{\mathrm{out}}(\mathrm{Y}) = s_7$). We additionally provide an explicit output-binding adapter (verified with six independent Yosys checks covering shared internal-load/output observation, aliases, primary-input passthrough, constants, and multi-output pins) that preserves $\mathcal{A}$ without retraining; external port loads are accounted for separately in timing/PPA analysis.

\subsection{Circuit-State-Constrained Decoding}
Autoregressive modeling captures the circuit distribution in the training data, but local token probabilities do not guarantee circuit-valid prefixes: an invalid endpoint reference or assignment may invalidate the current record, prevent complete demand coverage, or introduce a combinational cycle. ELDA therefore introduces a Circuit-State Manager that converts circuit legality into a prefix-dependent legal support set.

As shown in Fig.~\ref{fig:overview}(c), at step $t$, the manager maps prefix $y_{<t}$ to partial state $q_t$, tracking section and record position, declared cells, demands, and sources, per-source assignment progress, unassigned demands, and the combinational dependency graph. Let $\mathcal{V}(q_t)$ denote the legal token set. For $\mathcal{V}(q_t) \neq \emptyset$, ELDA samples from
\begin{equation}
\begin{aligned}
\widetilde{p}_\theta(v \mid y_{<t}, q_t) &= \frac{p_\theta(v \mid y_{<t})\mathbf{1}[v \in \mathcal{V}(q_t)]}{Z_t}, \\
Z_t &= \sum_{v' \in \mathcal{V}(q_t)} p_\theta(v' \mid y_{<t}).
\end{aligned}
\label{eq:masked_sampling}
\end{equation}
Only illegal tokens are masked, preserving the model's relative probabilities over legal continuations without modifying parameters or applying post-generation repair. $\mathcal{V}(q_t)$ enforces three classes of constraints. \textbf{Structural and endpoint constraints} require valid record ordering, field types, object references, and Liberty-compatible pins.
\textbf{Assignment constraints} require each \texttt{SOURCE\_LOAD} pointer-list length to equal its declared count within $b(s)$ while every demand is assigned exactly once. To prevent dead ends without backtracking, the manager checks remaining-assignment feasibility using progressive tests of increasing cost (a near-linear Gale--Ryser counting test at every step, max-flow when $\le 32$ demands remain, and exact search when $\le 8$ remain).
\textbf{Topology constraints} incrementally update the combinational dependency graph and reject self-drives or directed combinational cycles, while sequential cells terminate combinational propagation to allow feedback across registers.

\begin{algorithm}[t]
\caption{Deterministic Liberty-Aware Graph Realization and Audit}
\label{alg:realize}
\small
\textbf{Require:} Generated graph $G = (V, E, R, Y)$; Liberty library $\mathcal{L}$\\
\textbf{Ensure:} Realized object $H$ or $\perp$, audit trace $\Delta$, and status
\begin{algorithmic}[1]
\STATE $(H, \Delta) \gets (\emptyset, \emptyset)$
\STATE $\bar{E} \gets \mathrm{NormalizeEdges}(E;\, \Delta)$
\STATE $(C, N, \bar{E}_{\mathrm{keep}}) \gets \mathrm{ResolveRoles}(V, \bar{E}, R, Y, \mathcal{L};\, \Delta)$
\STATE $(\tau, F_{\mathrm{imp}}) \gets \mathrm{ResolveCellTypes}(C, \bar{E}_{\mathrm{keep}}, Y, \mathcal{L};\, \Delta)$
\STATE $S \gets \mathrm{CreateOutputEndpoints}(C, \tau, \mathcal{L})$
\STATE $M \gets \mathrm{MatchOutputs}(S, N, \bar{E}_{\mathrm{keep}})$
\IF{$F_{\mathrm{imp}} \neq \emptyset$}
  \STATE $\tau \gets \mathrm{RefineImputedTypes}(F_{\mathrm{imp}}, \bar{E}_{\mathrm{keep}}, M, \tau, \mathcal{L};\, \Delta)$
  \STATE $S \gets \mathrm{CreateOutputEndpoints}(C, \tau, \mathcal{L})$
  \STATE $M \gets \mathrm{MatchOutputs}(S, N, \bar{E}_{\mathrm{keep}})$
\ENDIF
\FOR{each $c \in C$ in fixed order}
  \STATE $O_c \gets \mathrm{OutputIncidences}(c, \bar{E}_{\mathrm{keep}}, M)$
  \STATE $I_c \gets \mathrm{InputIncidences}(c, \bar{E}_{\mathrm{keep}}, O_c)$
  \STATE $Q_c \gets \mathrm{CompleteOutputEndpoints}(c, O_c, \tau, M, \mathcal{L};\, \Delta)$
  \STATE $A_c \gets \mathrm{AssignInputPins}(c, I_c, \tau, \mathcal{L};\, \Delta)$
  \STATE $B_c \gets \mathrm{CompleteInputSources}(A_c, M;\, \Delta)$
  \STATE $H \gets \mathrm{AppendCell}(H, c, Q_c, B_c)$
\ENDFOR
\IF{$\neg \mathrm{ValidateRealization}(H)$}
  \STATE \textbf{return} $(\perp, \Delta, \mathrm{RealizationFail})$
\ENDIF
\STATE $\mathrm{status} \gets \mathrm{YosysReadCheck}(\mathrm{EmitVerilog}(H))$
\STATE \textbf{return} $(H, \Delta, \mathrm{status})$
\end{algorithmic}
\end{algorithm}

Section transitions require record closure with consistent local counts. \texttt{EOS} additionally requires all records closed, all demands uniquely covered, count--list consistency, budget compliance, and topology safety. Only \texttt{EOS}-terminated samples are accepted; an empty legal set or length-limit termination is a decoding failure, not repaired.

\subsection{Deterministic Liberty-Aware Realization and Repair Audit}
General-purpose graph generators may capture circuit topology, but their cell-level outputs omit endpoint identities, legal pin assignments, and complete source-to-demand assignments. We therefore introduce a deterministic Liberty-aware procedure (Algorithm~\ref{alg:realize}) that attempts to realize each baseline output $G = (V, E, R, Y)$ under library $\mathcal{L}$---returning realized object $H$ (or $\perp$ upon failure), audit trace $\Delta$, and validation status---while recording every semantic completion and structural edit. Here $R$ and $Y$ denote node-role and cell-type annotations (\texttt{UNK} if missing); a format-only adapter converts each baseline output into $G$ without consulting reference netlists, and ``$; \Delta$'' appends audit events to $\Delta$. Algorithm~\ref{alg:realize} applies only to graph baselines; ELDA exports natively without repair.

\begin{table*}[t]
\centering
\small
\setlength{\tabcolsep}{2.4pt}
\begin{tabular}{@{}lcccccccccc@{}}
\toprule
& \textbf{Graph} & & \textbf{Deg.} & \textbf{Comp. Count} & \textbf{Comp. Frac.} & \textbf{LCC} & \textbf{Fanout} & \textbf{Src.-kind} & \textbf{Src.-pin} & \textbf{Depth} \\
\textbf{Method} & \textbf{Valid $\uparrow$} & \textbf{V.U.N. $\uparrow$} & \textbf{MMD$^2$ $\downarrow$} & \textbf{W1 $\downarrow$} & \textbf{W1 $\downarrow$} & \textbf{W1 $\downarrow$} & \textbf{TV $\downarrow$} & \textbf{TV $\downarrow$} & \textbf{TV $\downarrow$} & \textbf{W1 $\downarrow$} \\
\midrule
AutoGraph & 0.9941 & 0.9941 & \textbf{0.0578} & 17.5348 & 0.0052 & \textbf{0.0076} & 0.3741 & -- & -- & -- \\
G2PT & 0.9971 & 0.9971 & 0.0736 & 3.3027 & 0.0157 & 0.0188 & \textbf{0.3739} & -- & -- & -- \\
DiGress & \textbf{1.0000} & \textbf{1.0000} & 0.2798 & \textbf{0.9497} & \textbf{0.0044} & 0.0079 & 0.5970 & -- & -- & -- \\
\midrule
Freq.\ Sampler & 0.9219 & 0.9219 & 1.0282 & 0.6783 & 0.0838 & 0.4694 & 0.3558 & 0.0140 & 0.2535 & 1.3097 \\
$\mathrm{ELDA}_{\mathrm{unconst}}$ & 0.0020 & 0.0020 & 0.6480 & 1.0266 & 0.1566 & 0.1005 & 0.1958 & 0.0590 & 0.2991 & 0.4084 \\
$\mathrm{ELDA}_{\mathrm{syntax}}$ & 0.1553 & 0.1553 & 0.1329 & \textbf{0.1147} & 0.0257 & 0.0857 & 0.0860 & 0.0369 & 0.1643 & 0.1236 \\
\textbf{ELDA} & \textbf{1.0000} & \textbf{1.0000} & \textbf{0.0522} & 0.1670 & \textbf{0.0125} & \textbf{0.0123} & \textbf{0.0289} & \textbf{0.0020} & \textbf{0.1032} & \textbf{0.0481} \\
\bottomrule
\end{tabular}
\caption{Generation validity, diversity, and distributional fidelity over 1,024 one-shot attempts. Top: cell-level graph baselines (raw view); bottom: endpoint-aware methods (native Source--Demand view). Bold marks the best value within each view. All Graph-Valid outputs achieve 1.0000 Unique and 1.0000 Novelty.}
\label{tab:fidelity}
\end{table*}

Algorithm~\ref{alg:realize} normalizes incidences (\texttt{NormalizeEdges}, logging invalid endpoints, self-loops, and duplicates), resolves roles and cell types from port capacity (\texttt{ResolveRoles}, \texttt{ResolveCellTypes}), and matches legal output pins to nets (\texttt{MatchOutputs}) subject to $\deg_M(c,p) \le 1$ and $\deg_M(n) \le 1$, refining only imputed types when needed. In fixed identifier and Liberty order, it separates output and candidate input incidences, creates synthetic nets for unmatched outputs, assigns legal input pins within capacity, completes missing drivers, validates consistency, emits Verilog, and checks it with Yosys. Matching ties break lexicographically (Appendix E.3).

\section{Benchmark and Experiments}

\subsection{Dataset and Experimental Setup}
\paragraph{Dataset.} We construct 191,726 gate-level circuit samples from 1,029 permissively licensed RTL design--synthesis variants mapped to Nangate45 via a fixed Yosys/ABC flow before graph conversion and validation. Family-level splitting yields 170,940/9,396/11,390 train/val/test samples with no cross-split design IDs, base families, mapped-netlist duplicates, or near-duplicate RTL pairs (Appendices B--C).

\paragraph{Baselines.} We compare ELDA (164M decoder-only Transformer) with AutoGraph, G2PT, and DiGress \cite{chen2025autograph,chen2025g2pt,vignac2023digress}, retaining cell-type labels. Three controls isolate modeling from masking: the Frequency Sampler uses empirical training frequencies under full constraints; $\mathrm{ELDA}_{\mathrm{unconst}}$ removes all masks; and $\mathrm{ELDA}_{\mathrm{syntax}}$ retains only syntactic masks (Appendix D.4). We also evaluate a second learned architecture (GRU-SD) and capacity-matched ELDA models.

\paragraph{Protocol.} Each primary method makes 1,024 independent one-shot attempts without retries, filtering, or replacement. Sample-level rates use all 1,024 attempts; Unique and Novelty use Graph-Valid outputs. Recoverable distributional statistics compare against the fixed deduplicated test reference ($N = 11{,}390$). On an A100-40GB GPU, ELDA reaches $\approx 100$ tokens/s ($\approx 44$ circuits/h at the 8,095-token median), scaling roughly linearly with size (median 86--229\,s from $<64$ to $>112$ cells; peak GPU memory $<0.8$\,GiB; manager overhead $\approx 1/3$; Appendix D.3). Generation is a one-time, GPU-parallel offline cost reused across tasks.

\paragraph{Metrics.} General graph quality checks \emph{Graph Valid} (node types and edge references), \emph{Unique}, \emph{Novelty}, and \emph{V.U.N.} \cite{qin2025defog,du2021graphgt}. Structural fidelity \cite{you2018graphrnn,shirzad2022evaluating,thompson2022metrics} compares reference set $R$ and generated set $Q$ via: (i)~biased squared Gaussian-kernel \emph{Deg.\ MMD$^2$} over unit-mass degree histograms (bins 0--255 plus $256+$), with one training-derived bandwidth $\sigma_v^2$ per view (median positive squared distance over 256 strict-training objects: $\sigma^2 = 0.0206$ raw, $0.0159$ native); (ii)~reference-mean-normalized \emph{Comp.\ Count W1} and bounded \emph{Comp.\ Frac.\ W1},
\begin{equation}
d_{\mathrm{count}} = \frac{W_1(\mathcal{C}_R, \mathcal{C}_Q)}{\max(\bar{C}_R, 1)}, \quad
d_{\mathrm{frac}} = W_1(\mathcal{F}_R, \mathcal{F}_Q),
\label{eq:comp}
\end{equation}
where $\mathcal{C}_X = \{C(G)\}_{G\in X}$ and $\mathcal{F}_X = \{C(G)/N(G)\}_{G\in X}$ collect component counts $C$ and their ratios to node counts $N$, $\bar{C}_R$ is the reference mean, and $d_{\mathrm{frac}} \in [0,1]$; (iii)~\emph{LCC W1}; and (iv)~\emph{Fanout TV}.

Four circuit-specific success rates are computed over all attempts: \emph{Object Complete} (cells, endpoints, budgets, and complete $\mathcal{A}$ specified), \emph{Native Verilog} (repair-free structural export), \emph{ELDA Valid} (all constraints hold), and \emph{Native Yosys} (native export passes Yosys read/check). Endpoint fidelity uses combinational \emph{Depth W1}, \emph{Src.-kind TV}, and \emph{Src.-pin TV}. For baseline repair audits, Algorithm~\ref{alg:realize} logs audit events $\Delta_k^{(i)}$ of type $k$ for sample $i$, defining mean representation-completion and structural-modification burdens $R_x = \mathrm{Avg}_i \sum_{k \in K_x} |\Delta_k^{(i)}|$ for $x \in \{\mathrm{repr}, \mathrm{struct}\}$, with $K_{\mathrm{repr}} = \{$role, type, pin, assign$\}$ and $K_{\mathrm{struct}} = \{$syn-in, syn-out, stub, drop$\}$, and micro-averaged repair density
\begin{equation}
\mathrm{Repair/100D} = 100 \times \frac{\#\,\text{repair operations}}{\#\,\text{raw input demands}},
\label{eq:repair100d}
\end{equation}
where the numerator includes all operations counted by $R_{\mathrm{repr}}$ and $R_{\mathrm{struct}}$, while retention-only events ($k = \mathrm{ret}$) are reported separately; $\mathrm{Repair/100D}$ is an unweighted operation count rather than a minimum graph-edit distance. Distributional and endpoint metrics condition on recoverable native outputs---2, 159, 944, and 1,024 complete outputs for $\mathrm{ELDA}_{\mathrm{unconst}}$, $\mathrm{ELDA}_{\mathrm{syntax}}$, the Frequency Sampler, and ELDA, respectively---making partial-population distances (especially the two-object $\mathrm{ELDA}_{\mathrm{unconst}}$ row) diagnostic only; generic graph baselines lack endpoint identities and receive no endpoint metrics (Appendices E.1--E.2).

\begin{table*}[t]
\centering
\small
\setlength{\tabcolsep}{3.5pt}
\begin{tabular}{@{}lccccccccc@{}}
\toprule
& \textbf{Object} & \textbf{Native} & \textbf{ELDA} & \textbf{Native} & & & \textbf{Repair/} & \textbf{Inc.} & \textbf{Final} \\
\textbf{Method} & \textbf{Complete $\uparrow$} & \textbf{Verilog $\uparrow$} & \textbf{Valid $\uparrow$} & \textbf{Yosys $\uparrow$} & \textbf{$R_{\mathrm{repr}}$ $\downarrow$} & \textbf{$R_{\mathrm{struct}}$ $\downarrow$} & \textbf{100D $\downarrow$} & \textbf{Retention $\uparrow$} & \textbf{Yosys $\uparrow$} \\
\midrule
AutoGraph & 0.0000 & 0.0000 & 0.0000 & 0.0000 & 528.8115 & 347.8369 & 471.8143 & 0.9266 & 0.9941 \\
G2PT & 0.0000 & 0.0000 & 0.0000 & 0.0000 & 506.6240 & 25.4482 & 273.1503 & 0.9246 & 0.9971 \\
DiGress & 0.0000 & 0.0000 & 0.0000 & 0.0000 & 455.4951 & 1554.2002 & 1162.3035 & 0.2997 & \textbf{1.0000} \\
\textbf{ELDA} & \textbf{1.0000} & \textbf{1.0000} & \textbf{1.0000} & \textbf{1.0000} & \textbf{0.0000} & \textbf{0.0000} & \textbf{0.0000} & \textbf{1.0000} & \textbf{1.0000} \\
\bottomrule
\end{tabular}
\caption{Native exportability and repair burden over 1,024 one-shot generation attempts.}
\label{tab:repair}
\end{table*}

\subsection{Graph-Level and Endpoint-Level Distributional Quality}
Table~\ref{tab:fidelity} evaluates generation validity, diversity, and distributional fidelity. ELDA attains 1.0000 on Graph Valid, Unique, Novelty, and V.U.N. Among endpoint-aware methods, ELDA achieves the lowest Deg.\ MMD$^2$ (0.0522), Comp.\ Frac.\ W1 (0.0125), LCC W1 (0.0123), Fanout TV (0.0289), and endpoint distances (Src.-kind TV 0.0020, Src.-pin TV 0.1032, Depth W1 0.0481). Only on Comp.\ Count W1 does $\mathrm{ELDA}_{\mathrm{syntax}}$ score lower (0.1147 vs.\ 0.1670), as its 159 completed outputs are smaller (277 vs.\ 303 reference nodes) and component counts grow with size; node-normalized Comp.\ Frac.\ W1 reverses this. Across views, in a shared driver--load view of final circuits (same 11,390 references, one fixed kernel), ELDA attains Deg.\ MMD$^2$ of 0.0054 and LCC W1 of 0.0201 versus 1.10--1.14 and 0.81--0.87 for the repaired graph baselines, over 200$\times$ lower in Deg.\ MMD$^2$.

Controlled baselines disentangle learned modeling from constrained decoding: $\mathrm{ELDA}_{\mathrm{unconst}}$ and $\mathrm{ELDA}_{\mathrm{syntax}}$ reach only 0.0020 and 0.1553 completeness. Despite using the identical Circuit-State Manager, the Frequency Sampler reaches only 0.9219 completeness (80 failures: 66 length-limit hits and 14 early terminations) and 888/1024 strict/Yosys validity, with substantially worse Deg.\ MMD$^2$ (1.0282), LCC W1 (0.4694), and Depth W1 (1.3097). Thus, constraints enforce legal support, whereas learned modeling enables reliable completion and distributional fidelity.

\subsection{Direct Export and Repair Burden}
Table~\ref{tab:repair} evaluates whether each method's native output supports direct materialization. Generic graph generators produce only cell-level representations and score 0 on Object Complete, Native Verilog, ELDA Valid, and Native Yosys. After Algorithm~\ref{alg:realize}, 99.41\%--100\% pass Yosys at a cost of 273.1503--1162.3035 repair operations per 100 raw demands; DiGress incurs $R_{\mathrm{repr}} = 455.4951$, $R_{\mathrm{struct}} = 1554.2002$, and retains only 29.97\% of generated incidences. ELDA scores 1.0000 on all native metrics with zero repairs and 100\% incidence retention. A standalone nontriviality and synthesis-retention audit finds 99.97\% PO-cone coverage, 100\% PO+sequential-cone coverage, 99.97\% cell retention after Yosys optimization, no constant-only cells or constant-output partitions, median combinational depth 3 (matching test references), and realistic logic-simulation toggling (45\% vs.\ 43\% on real circuits; Appendices E.3 and E.6).

\subsection{Design-Level Assembly, Scaling, and Portability}
We evaluate 100 target designs (744--1,593 cells) using a fixed pool of 1,024 candidates per method, generated unconditionally without access to target scaffolds. Distinct candidates are retrieved per slot by matching cell, net, and boundary counts and cell-type histograms; a frozen adapter restores interface compatibility without modifying candidate internals, and ordinary one-to-one boundary binding is not counted as repair.

Table~\ref{tab:assembly} reports standalone representation completion ($R_{\mathrm{repr}}$), structural modification ($R_{\mathrm{struct}}$), and scaffold adaptation ($A_{\mathrm{asm}}$), where $A_{\mathrm{asm}}$ counts same-net-reuse remapping and undriven-load promotion; as interface adaptation rather than standalone repair, it is reported separately. All methods pass Yosys, synthesis, place-and-route, and GDS export on 100/100 designs with zero routing violations, whereas graph baselines require heavy standalone repair and $A_{\mathrm{asm}} = 602.0\text{--}1184.4$. ELDA incurs zero standalone repair and reduces interface adaptation to $A_{\mathrm{asm}} = 20.8 \pm 16.5$; it also attains the lowest design-level Comp.\ Count W1 ($0.45 \pm 0.16$) and LCC W1 ($0.0105 \pm 0.0022$) and retains 100\% of instances exactly after removing \texttt{keep} attributes and running \texttt{opt\_clean -purge} (Appendix E.4).

\paragraph{Scaling and Cross-Library Portability.} While direct generation targets bounded partitions (up to 151 cells), applying the same 1,024-candidate pool and assembly rules to 20 test designs of up to 12,558 cells (up to 162 partitions) yields 20/20 Yosys passes. Remapping 128 frozen ELDA netlists across three libraries (Nangate45, SKY130 HD, IHP SG13G2) under two ABC recipes achieves 768/768 legal mappings (126/128 formally equivalent per setting; the same two asynchronous-FF cases are inconclusive even under Nangate45 self-remap).

\begin{table*}[t]
\centering
\small
\setlength{\tabcolsep}{1.8pt}
\begin{tabular}{@{}lcccccccc@{}}
\toprule
& \textbf{$R_{\mathrm{repr}}$} & \textbf{$R_{\mathrm{struct}}$} & \textbf{$A_{\mathrm{asm}}$} & \textbf{Yosys} & \textbf{Routed} & \textbf{Comp. Count} & \textbf{LCC} & \textbf{Exact Ret.} \\
\textbf{Method} & \textbf{$\downarrow$} & \textbf{$\downarrow$} & \textbf{$\downarrow$} & \textbf{$\uparrow$} & \textbf{GDS $\uparrow$} & \textbf{W1 $\downarrow$} & \textbf{W1 $\downarrow$} & \textbf{$\uparrow$} \\
\midrule
AutoGraph & $5856.9 \pm 2315.2$ & $4071.6 \pm 1263.8$ & $629.0 \pm 126.7$ & 100/100 & 100/100 & $1.20 \pm 0.73$ & $0.0107 \pm 0.0047$ & $0.9715 \pm 0.0299$ \\
G2PT & $6017.1 \pm 1585.6$ & $301.1 \pm 105.2$ & $602.0 \pm 124.4$ & 100/100 & 100/100 & $7.70 \pm 2.37$ & $0.0139 \pm 0.0053$ & $0.9532 \pm 0.0494$ \\
DiGress & $5437.7 \pm 1213.5$ & $4988.7 \pm 1732.7$ & $1184.4 \pm 630.8$ & 100/100 & 100/100 & $11.80 \pm 3.70$ & $0.0211 \pm 0.0047$ & $0.9974 \pm 0.0033$ \\
\textbf{ELDA} & $\mathbf{0.0 \pm 0.0}$ & $\mathbf{0.0 \pm 0.0}$ & $\mathbf{20.8 \pm 16.5}$ & 100/100 & 100/100 & $\mathbf{0.45 \pm 0.16}$ & $\mathbf{0.0105 \pm 0.0022}$ & $\mathbf{1.0000 \pm 0.0000}$ \\
\bottomrule
\end{tabular}
\caption{Repair burden and design-level assembly results over 100 target designs. Comp.\ Count and LCC W1 compare each assembled design with its target design. Values are mean $\pm$ standard deviation, except for tool-flow success counts.}
\label{tab:assembly}
\end{table*}

\subsection{Ablation Studies}
\begin{table}[t]
\centering
\small
\setlength{\tabcolsep}{2pt}
\begin{tabular}{@{}llcc@{}}
\toprule
\textbf{Comp.} & \textbf{Removed or replaced by} & \textbf{Valid $\uparrow$} & \textbf{MMD$^2$ $\downarrow$} \\
\midrule
Repr. & w/o boundary identity & 0.002 & -- \\
      & w/o per-source budget & 0.886 & -- \\
      & w/o full-load assignment & 0.000 & -- \\
      & w/ cell-level demand & 0.000 & -- \\
\midrule
Manager & no masks ($\mathrm{ELDA}_{\mathrm{unconst}}$) & 0.002 & -- \\
        & syntax masks only ($\mathrm{ELDA}_{\mathrm{syntax}}$) & 0.046 & -- \\
        & w/o budget mask & 0.292 & -- \\
        & w/o completion \texttt{EOS} & 0.497 & -- \\
\midrule
Model & Frequency Sampler & 0.867 & 1.020 \\
      & GRU-SD (4.45M, 3 seeds) & 0.988--1.000 & 0.21--0.72 \\
      & ELDA-small (13.4M) & 1.000 & 0.158 \\
      & ELDA-tiny (413K) & 0.992 & 0.242 \\
\midrule
\textbf{Full} & \textbf{ELDA (164M)} & \textbf{1.000} & \textbf{0.057} \\
\bottomrule
\end{tabular}
\caption{Component ablation. Valid: strict ELDA/Native Yosys validity over 1,024 attempts (256 for GRU-SD, ELDA-small, and ELDA-tiny). MMD$^2$: native Deg.\ MMD$^2$ on the first 237 complete outputs (--: not applicable).}
\label{tab:ablation}
\end{table}

Table~\ref{tab:ablation} isolates each component of ELDA (Appendix E.5). \textbf{Representation:} removing boundary identity or per-source budgets degrades validity, while removing full-load assignments or per-pin demands drops full-assignment or pin-slot recovery to 0.000 (matching cell-level graph generators in Table~\ref{tab:repair}). \textbf{Circuit-State Manager:} removing all masks or retaining only syntactic masks collapses strict/Yosys validity (47/1024 for $\mathrm{ELDA}_{\mathrm{syntax}}$), while dropping the budget mask (0.301 Assignment Complete) or completion-gated \texttt{EOS} likewise breaks feasibility and complete termination.

\paragraph{Learned Model and Capacity.} Under the identical representation and manager, the non-neural Frequency Sampler loses both validity and fidelity, and replacing the Transformer with a two-layer GRU (\emph{GRU-SD}, 4.45M, 3 seeds; 253--256/256 valid) degrades every fidelity metric under the Table~\ref{tab:ablation} protocol (Comp.\ Count W1 0.44--1.15 vs.\ 0.168 for ELDA; LCC W1 0.055--0.14 vs.\ 0.016). At matched parameter budgets, \emph{ELDA-small} (13.4M vs.\ 13.2M unique G2PT parameters) achieves 256/256 Native Yosys (G2PT 0/1024) and \emph{ELDA-tiny} (413K vs.\ DiGress 413K, via a shared rank-8 factorized embedding) achieves 254/256 (DiGress 0/1024), with shared-view Deg.\ MMD$^2$ of 0.013 and 0.088 versus 1.138 (G2PT), 1.095 (DiGress), and 0.0054 (full ELDA).

\subsection{Downstream Physical-Design Utility}
\begin{table}[t]
\centering
\small
\setlength{\tabcolsep}{2.5pt}
\begin{tabular}{@{}lcccc@{}}
\toprule
\textbf{Task (MAE / R$^2$)} & \textbf{Real only} & \textbf{+Freq.} & \textbf{+ELDA} & \textbf{$\Delta$} \\
\midrule
\multicolumn{5}{@{}l}{\emph{Combinational}} \\
Pin arrival (ps)     & 3.77 (.93) & 3.61 (.94) & \textbf{2.75 (.96)} & $-$27\% \\
Path delay (ps)      & 39.0 (.67) & 33.3 (.77) & \textbf{24.5 (.91)} & $-$37\% \\
Wirelength ($\mu$m)  & 21.2 (.72) & 19.9 (.74) & \textbf{17.0 (.82)} & $-$20\% \\
Power (nW)           & 61 (.82)   & 58 (.84)   & \textbf{43 (.91)}   & $-$30\% \\
Sw.\ activity (\%)   & 1.36 (.77) & 1.30 (.76) & \textbf{0.93 (.88)} & $-$32\% \\
\midrule
\multicolumn{5}{@{}l}{\emph{Sequential}} \\
Min.\ clock (ps)     & 23.6 (.46) & 20.5 (.61) & \textbf{17.7 (.71)} & $-$25\% \\
Power (nW)           & 147 (.80)  & 152 (.79)  & \textbf{92 (.86)}   & $-$37\% \\
Wirelength ($\mu$m)  & 27.3 (.77) & 17.9 (.90) & \textbf{16.3 (.91)} & $-$40\% \\
\bottomrule
\end{tabular}
\caption{Held-out MAE (R$^2$) of a pin-aware GNN trained on 64 real circuits alone or with Frequency-Sampler or ELDA circuits (256 test circuits from 27 unseen families; 3 seeds). $\Delta$: MAE change vs.\ real only.}
\label{tab:downstream}
\end{table}

\paragraph{Physical-Design Prediction.} Circuits are placed with OpenROAD \cite{ajayi2019openroad}; timing, wirelength, and power come from OpenSTA with placement-estimated parasitics, and switching activity from 4,096-vector simulation. A 4-layer pin-aware GNN (81.5K parameters) trains on 64 real circuits alone or with valid ELDA or Frequency-Sampler pools (combinational: 189 vs.\ 94; sequential PI-clocked timing/power: 322 vs.\ 165; sequential wirelength: 833 vs.\ 794) and tests on 256 held-out real circuits. In Table~\ref{tab:downstream}, ELDA reduces held-out MAE by 20--37\% across all five combinational tasks and 25--40\% across all three sequential tasks, beating Frequency-Sampler augmentation and recovering 60--92\% of the gain from 256 extra real circuits on six tasks while matching or exceeding it on the other two. Across 32--512 real circuits, gains are largest when data are scarce (path-delay R$^2$ 0.66$\to$0.92 at 32); at 64, ELDA matches real-only training on 2.3--6.4$\times$ as many real circuits and beats repaired graph-generator netlists at every budget (curves in the code repository).

\paragraph{Generative Placement.} Fine-tuning ChipDiffusion \cite{lee2025chipdiffusion} on 16 real designs (1k--8k cells) plus 60 scaffold-assembled ELDA designs improves held-out cluster placement HPWL on 28 unseen designs by 3.1\% over real-only fine-tuning (0.969 vs.\ 1.000; winning 26--27/28 designs per seed)---twice the gain of 60 of its own synthetic circuits (1.5\%, 0.985) and nearly matching 60 extra real designs (3.3\%, 0.967)---while lowering final DREAMPlace wirelength \cite{lin2019dreamplace} by 1.3\% (0.987 vs.\ 0.994 synthetic, 0.986 real). Real-only fine-tuning falls below the released checkpoint, which, among generated data, only ELDA improves on (1.4\% vs.\ 1.6\% for 60 extra real designs).

\section{Conclusion}
We presented ELDA, a repair-free framework for endpoint-complete gate-level circuit generation via Source--Demand serialization and circuit-state-constrained decoding. ELDA preserves graph- and endpoint-level fidelity while exporting structural Verilog without repair, scales to multi-partition designs and multiple libraries, and improves downstream physical-design prediction and generative placement. Sequence length and decoding-state complexity currently limit direct generation to bounded-size partitions; future work will address hierarchical full-design generation, native multi-library generation, and functional verification.

\section*{Acknowledgments}
This work was supported by the Fundamental Research Funds for the Central Universities (No.~30923010602) and the Major Science and Technology Project of Jiangsu Province (No.~BG2025012).

\bibliography{aaai2027}

\end{document}